\documentclass[letterpaper, 10 pt, conference]{ieeeconf}

\IEEEoverridecommandlockouts                              % Needed for the \thanks command.

\usepackage{amsmath}
\usepackage{amssymb}
\usepackage{graphicx}
\usepackage{booktabs}
\usepackage{cite}
\usepackage[hidelinks]{hyperref}

\title{\LARGE \bf
Floating-Base Distillation: Accelerating RL Skill Training over Humanoid Whole-Body Controllers
}

\author{Devin Crowley$^{1}$, Aayam Shrestha$^{1}$, and Alan Fern$^{1}$% <-this % stops a space
\thanks{This work has been submitted to the IEEE for possible publication. Copyright may be transferred without notice, after which this version may no longer be accessible.}%
\thanks{$^{1}$The authors are with the Department of Electrical Engineering and Computer Sciences,
        Oregon State University, United States
        (e-mail: crowleyd@oregonstate.edu; shrestaa@oregonstate.edu; alan.fern@oregonstate.edu)}%
}

\begin{document}

\maketitle
\thispagestyle{empty}
\pagestyle{empty}

%%%%%%%%%%%%%%%%%%%%%%%%%%%%%%%%%%%%%%%%%%%%%%%%%%%%%%%%%%%%%%%%%%%%%%%%%%%%%%%%
\begin{abstract}
    Humanoid skills are often trained with reinforcement learning (RL) on top of a whole-body controller (WBC) that exposes a floating-base interface.
    Through this interface, a task-specific skill controller issues arm targets and root commands for torso velocity and posture, while the WBC abstracts away the legs and drives their motors.
    Yet every training step still simulates the full legged robot, and the legs dominate the cost of humanoid simulation.
    We instead train skills on a floating-base model of the robot, which omits the legs.
    A floating-base controller (FBC) stands in for the WBC by driving the arm motors and simulation-only forces and torques on the legless torso.
    The baseline \emph{Direct FBC} gives the skill controller direct control of its root motion, but its idealized dynamics can produce skills that fail on the WBC.
    We therefore introduce the \emph{Mimic FBC}, which is trained with RL to reproduce the WBC's upper-body trajectories given the same commands.
    Two ingredients make it accurate enough for skills to transfer.
    First, it is trained across the WBC's dynamics randomization (DR) distribution.
    Second, its training data include end-effector force perturbations, without which the weight of a held object drives it out of distribution.
    We evaluate four box-manipulation skills on the WBC in simulation, under the DR that the WBC was trained with for hardware transfer.
    The Direct FBC suffices on stepping tasks, where the WBC tracks the root commands closely.
    On standing tasks, the Mimic FBC is needed for skills to approach the performance of training on the WBC.
    Both FBCs cut simulation time per policy step, by $1.7$--$2.7\times$ on CPU and more than $4\times$ on GPU.
\end{abstract}

% ieeeconf locks out the keywords environment in conference mode.

%%%%%%%%%%%%%%%%%%%%%%%%%%%%%%%%%%%%%%%%%%%%%%%%%%%%%%%%%%%%%%%%%%%%%%%%%%%%%%%%
\section{Introduction}
\label{sec:intro}

A common pattern for loco-manipulation on humanoid robots is hierarchical.
A task-specific high-level controller, or \emph{skill controller}, outputs a low-dimensional command specifying the desired motion of the arms and torso~\cite{kim2026hanoi, he2025viral, li2025amo, ben2025homie}.
A task-agnostic \emph{low-level controller}, reused by every skill, realizes that command by setting the targets of a PD controller that drives the motors.
On the \emph{whole-body model} of the robot, which includes the legs, the low-level controller is a \emph{whole-body controller (WBC)}.
Many WBCs support a \emph{floating-base interface}, which abstracts away the legs~\cite{dugar2025mhc, cheng2024expressive, ben2025homie, li2025amo}.
Through it, the skill controller specifies only arm joint targets and a six-dimensional root command (Section~\ref{sec:problem:whole}).
This division simplifies skill learning.
The WBC absorbs the hard parts of humanoid control, such as balance, ground contact, and whole-body coordination.
The skill controller is left with a small action space rather than the contact-rich problem of controlling every joint while staying upright.

\begin{figure}[t]
\centering
\includegraphics[trim=422 100 378 180, clip, width=0.48\columnwidth]{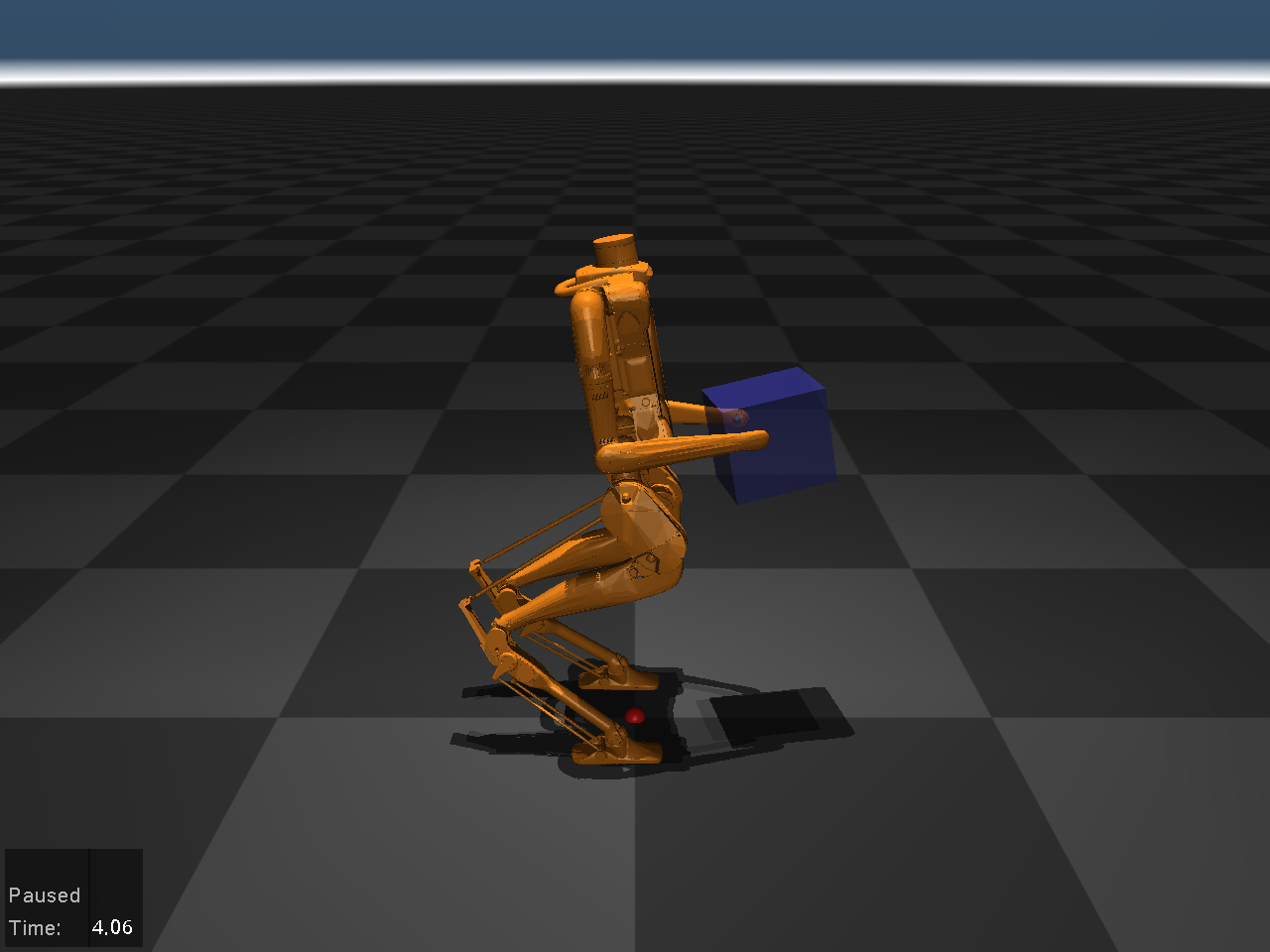}\hfill
\includegraphics[trim=438 20 362 260, clip, width=0.48\columnwidth]{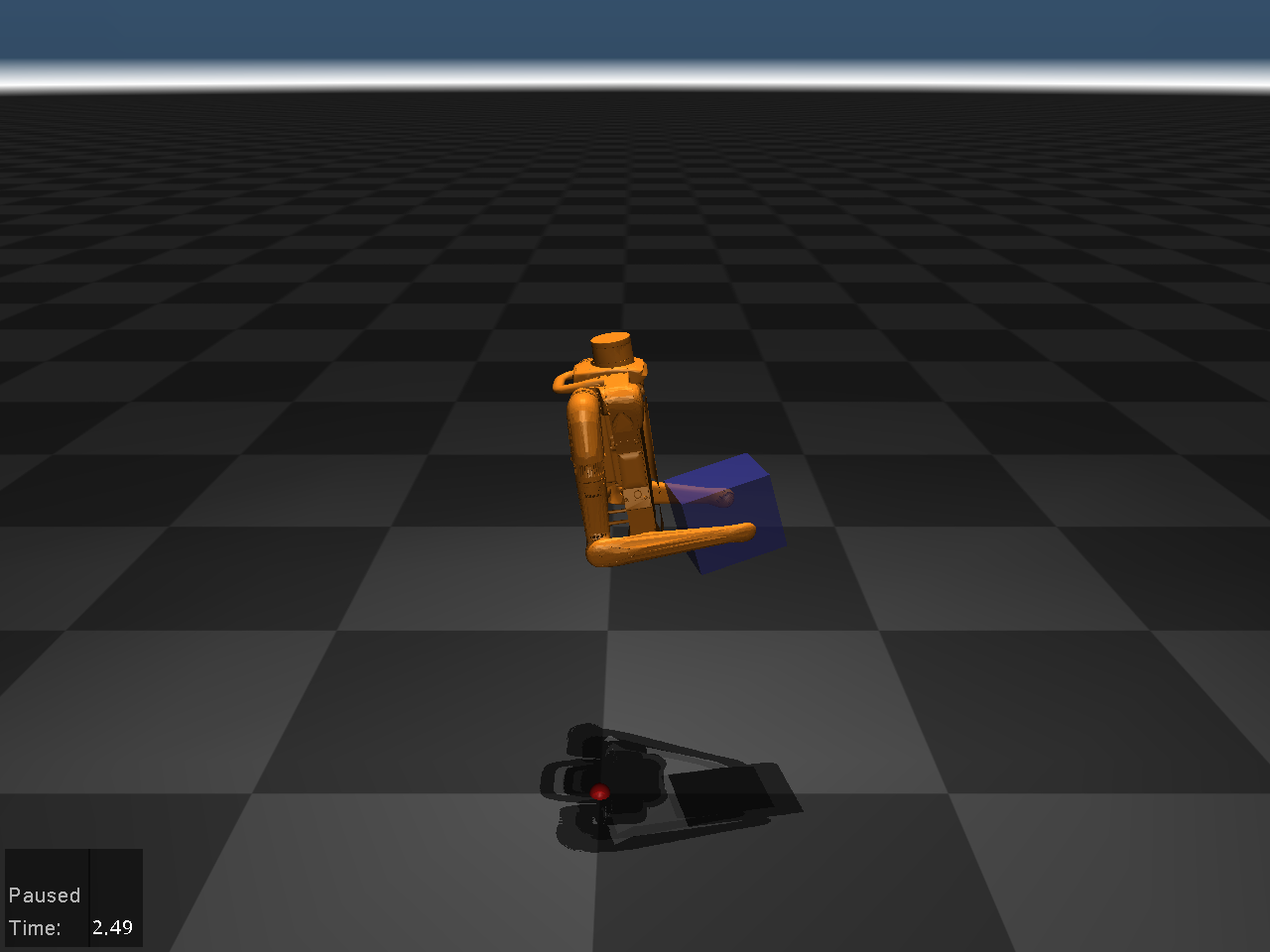}
\caption{Digit V3 holding a box on the whole-body model under the WBC (left) and on the floating-base model under the Mimic FBC (right).
The floating-base model has no legs, and simulation-only forces and torques support the torso.}
\label{fig:teaser}
\end{figure}

\begin{figure}[t]
\centering
\includegraphics[width=\columnwidth]{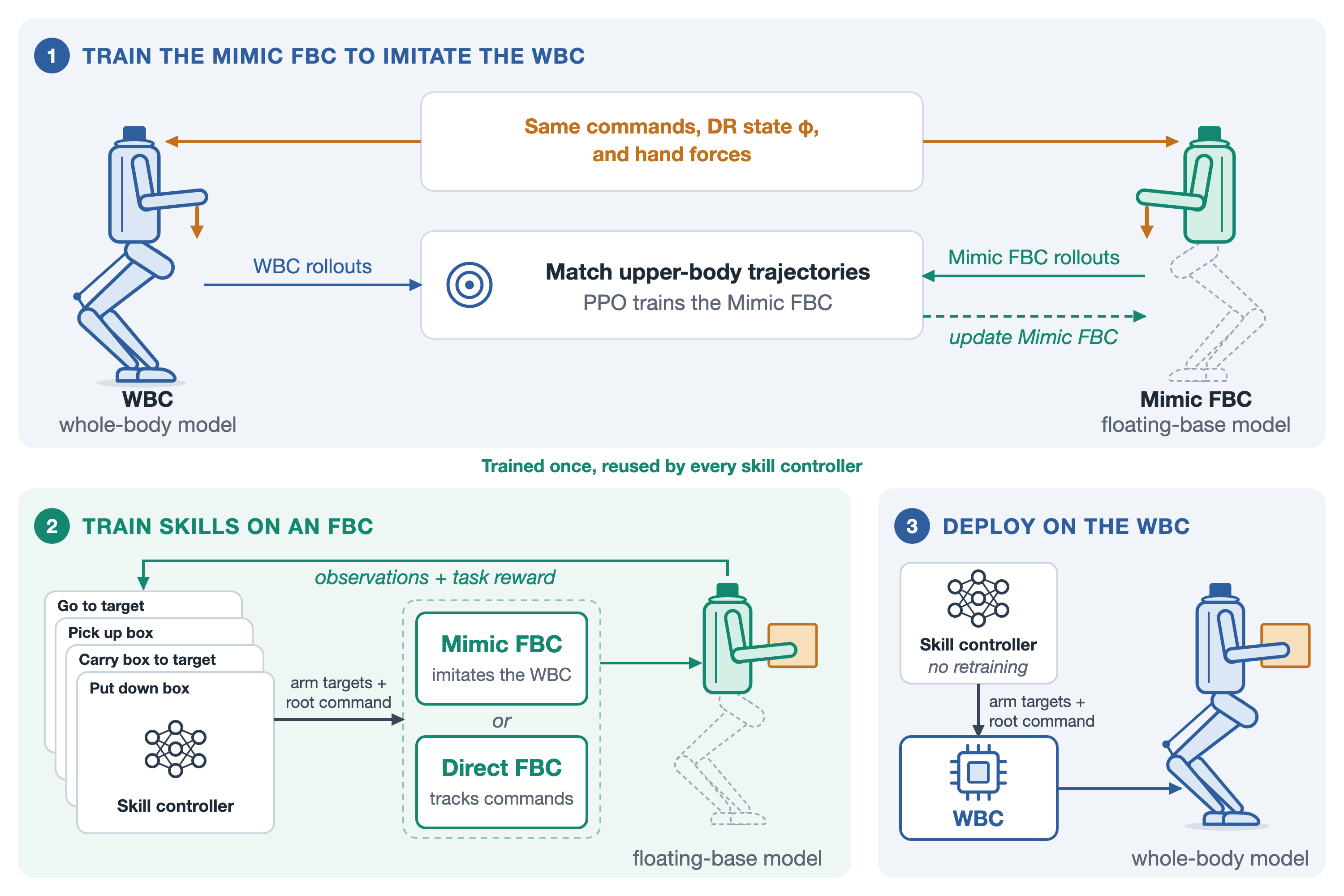}
\caption{Overview.
(1)~The Mimic FBC is trained by trajectory alignment to imitate the WBC.
Both are driven by the same commands, dynamics randomization (DR) state~$\phi$, and end-effector forces.
The Mimic FBC is trained with PPO, with a reward for matching the WBC's upper-body trajectories.
(2)~Skill controllers are trained on the floating-base model, which has no legs.
They use either the Direct FBC or the Mimic FBC to drive the arm motors and the simulation-only forces and torques that move the torso.
(3)~The trained skill controllers are deployed on the WBC and the whole-body model without retraining.}
\label{fig:overview}
\end{figure}

Such skills are typically trained in simulation with reinforcement learning (RL) and then deployed on hardware~\cite{dao2023simtoreal, yin2025visualmimic, he2025viral}.
To transfer, they are trained under dynamics randomization (DR), which randomizes the physical parameters of the simulation~\cite{peng2018dynrand}.
The floating-base interface simplifies skill learning but not the simulation.
Every training step still simulates the whole-body model, and the legs dominate the cost of a humanoid simulation.
Their complexity comes from numerous articulations, closed-loop kinematic chains, and frequent ground contacts, which consume most of the runtime budget of physics engines like MuJoCo~\cite{todorov2012mujoco} and Isaac Sim~\cite{nvidia2025isaacsim}, even though the skill controller never commands the legs directly.
In principle, the legs need not be simulated during skill training at all.
The skill controller can instead be trained on a \emph{floating-base model} of the robot, which omits the legs (Fig.~\ref{fig:teaser}).
A \emph{floating-base controller (FBC)} drives this model in place of the WBC and supports the same floating-base interface.
It sets PD targets for the arm motors and for simulation-only forces and torques that act on the legless torso.
For skills to transfer, the FBC must reproduce the floating-base dynamics that the skill controller would experience under the WBC, including its imperfections.
We therefore frame our goal as sim-to-sim transfer, with a target simulation already known to transfer to hardware.
On the Digit humanoid, box loco-manipulation skills trained under DR have transferred to hardware both as standalone policies~\cite{dao2023simtoreal} and as skills on top of the same WBC we use~\cite{kim2026hanoi}.
Our target is that WBC on the whole-body model, under the DR it was trained with.
A skill trained with an FBC is evaluated there, and success in this target is our proxy for hardware transfer.

The simplest FBC, which we use as a baseline, drives the floating base directly from the root command.
Under the \textbf{Direct FBC}, the torso is a free rigid body driven to the commanded velocities, turn rate, and posture.
The skill controller thus effectively commands its own torso.
This works for tasks where the WBC tracks the root commands accurately.
It fails where the WBC deviates from them in ways the skill controller must learn to account for.

Box manipulation exhibits both cases.
In \emph{stepping tasks}, the WBC balances with continual footsteps and can absorb the weight of a held box while following the root commands.
In \emph{standing tasks}, a held box can tip the WBC into recovery steps, which count as task failure.
Whether this happens depends on how the skill controller handles the box, so the skill controller must experience these stumbles during training.
The Direct FBC never produces them.

To handle such tasks, we introduce the \textbf{Mimic FBC}, a learned FBC that drives the same simulation-only forces and torques.
It is trained by trajectory alignment.
Given the same commands, DR parameters, and hand forces as a recorded WBC rollout, it is rewarded for reproducing the WBC's upper-body motion.
The objective is to imitate the WBC, including its idiosyncrasies and stumbles, rather than to optimally track the root command.
Ideally, a skill controller trained on the Mimic FBC and deployed on the WBC sees no surprises at evaluation time.
Because skills are evaluated under the WBC's DR, the Mimic FBC must reproduce the WBC across that DR distribution, not only under nominal parameters.
We therefore train it across the full distribution and condition it on each target trajectory's DR parameters.
Skill controllers trained on it then face an approximation of the dynamics variation they would face on the WBC.
We instantiate this approach on the Digit V3 humanoid, using the Masked Humanoid Controller (MHC)~\cite{dugar2025mhc, shrestha2024mhc} as the WBC.

Reproducing the WBC's response to a held object requires one additional ingredient.
Our WBC, like other general-purpose WBCs, is trained on free-space arm motions, but the target trajectories must also cover how it deviates under heavy loads, which its own training data never exhibits.
We induce these deviations with randomized end-effector force perturbations rather than task-specific data, which keeps the Mimic FBC task-agnostic (Section~\ref{sec:method:eeforce}).
Fig.~\ref{fig:overview} summarizes the resulting pipeline.
The Mimic FBC is trained once to imitate the WBC.
Skill controllers are then trained on the floating-base model using either the Mimic FBC or the Direct FBC.
Finally, they are deployed on the WBC without retraining.

\paragraph{Contributions}
\begin{enumerate}
    \item \textbf{The Mimic FBC:} a learned FBC trained by trajectory alignment to reproduce a WBC's floating-base dynamics on a legless floating-base model.
    Skill controllers trained on it transfer to the WBC.
    We find that adding end-effector force perturbations to the target trajectories when training the Mimic FBC is essential for transfer on object manipulation tasks.
    We instantiate the Mimic FBC for the Digit V3 humanoid.
    \item \textbf{An empirical evaluation} across four box-manipulation skills, each evaluated on the WBC under the DR it was trained with for hardware transfer.
    The Direct FBC baseline suffices on stepping tasks but fails on standing tasks, where the Mimic FBC approaches the performance of training on the WBC.
    Both FBCs substantially reduce skill-training time relative to training on the WBC.
\end{enumerate}

%%%%%%%%%%%%%%%%%%%%%%%%%%%%%%%%%%%%%%%%%%%%%%%%%%%%%%%%%%%%%%%%%%%%%%%%%%%%%%%%
\section{Related Work}
\label{sec:related}

\paragraph{Whole-body humanoid control} A growing line of work trains a single low-level whole-body controller that accepts commands at multiple levels of specificity.
The MHC~\cite{dugar2025mhc, shrestha2024mhc} consumes masked motion directives that range from full-body mimicry to root-only joystick locomotion.
HOVER~\cite{he2024hover} learns a single neural whole-body controller that handles many command modes by distillation, and Stand-and-Walk (SaW)~\cite{vanmarum2024saw} focuses on robust standing and walking on the Digit humanoid.
H2O~\cite{he2024h2o} learns real-time whole-body teleoperation.
Expressive Whole-Body Control~\cite{cheng2024expressive}, AMO~\cite{li2025amo}, and HOMIE~\cite{ben2025homie} pair upper-body joint targets with root velocity and height commands, an interface close to ours.
Skills built on any of these controllers are trained on the whole-body model, so every training step pays the full cost of simulating the legs.
For skills that support the floating-base interface, we avoid simulating the legs during training.
We demonstrate this by training skills on FBCs that stand in for the MHC.

\paragraph{Hierarchical loco-manipulation} Many loco-manipulation systems place a task-specific policy on top of a pretrained low-level controller.
They differ in how the high-level policy is learned.
In one line of work, it is learned by imitation from demonstrations.
OmniH2O~\cite{he2024omnih2o} and HumanPlus~\cite{fu2024humanplus} collect demonstrations by teleoperating a humanoid through an RL-trained whole-body controller, then train skills by imitation on the logged data.
DemoHLM~\cite{fu2025demohlm} expands a single demonstration into a synthetic dataset in simulation and trains skills by imitation on top of a WBC.
In the other line, which our work targets, the high-level policy is trained with RL in simulation.
VBC~\cite{liu2024vbc} trains a high-level policy that sends end-effector and body-velocity commands to a low-level whole-body policy on a quadruped with an arm.
Puppeteer~\cite{hansen2025puppeteer} trains a high-level agent that commands a low-level tracking agent on a simulated humanoid.
VisualMimic~\cite{yin2025visualmimic} and VIRAL~\cite{he2025viral} train humanoid loco-manipulation skills on top of a keypoint tracker and the HOMIE WBC, respectively, and transfer them to hardware.
VIRAL's high-level policy sends velocity and arm commands to its WBC, an interface much like ours, and its state-based RL stage runs on 16 GPUs.
Closest to our setting, Humanoid Hanoi~\cite{kim2026hanoi} trains similar box-manipulation skills on top of the MHC on Digit.
In these RL-based works, every step of high-level training simulates the full robot, including its legs.
FBCs remove this cost for skills that use a floating-base interface.

\paragraph{Simulator grounding} Training the Mimic FBC is a form of simulator grounding, which modifies a source simulator so that its trajectories match those of a target system.
Grounded action transformation~\cite{hanna2017grounded, karnan2020rgat} learns to transform the actions sent to a simulator so that it reproduces the transitions of another simulator or of the real robot.
Christiano et al.~\cite{christiano2016inversedynamics} instead adapt a simulation-trained policy to the real robot with a learned inverse dynamics model.
ASAP~\cite{he2025asapaligningsimulationrealworld} is the closest to our approach.
It records humanoid trajectories on hardware and replays their actions in simulation, starting from the recorded states.
A residual action model is trained with RL to reduce the gap between the simulated and recorded next states.
Starting rollouts from states on a reference trajectory follows the reference state initialization of DeepMimic~\cite{2018-tog-deepmimic}.
We follow this recipe with three differences.
First, the source is a deliberately simplified floating-base model, and the target is the WBC on the whole-body model, both in simulation.
Second, we replay the WBC's inputs, namely the commands and end-effector forces, rather than its actions.
On the arms, the Mimic FBC adds a residual to the replayed arm targets, much like ASAP.
The root has no such base action, because the WBC's leg PD targets have no counterpart on the floating-base model, so the Mimic FBC produces the root PD targets on its own.
Third, the target is randomized, and the Mimic FBC is conditioned on its DR parameters.

\paragraph{Dynamics randomization} DR trains a policy under randomized physical parameters so that it is robust to the mismatch between simulation and hardware~\cite{peng2018dynrand, tan2018agilelocomotion, andrychowicz2020dexterous}.
It is the standard route to sim-to-real transfer on legged robots~\cite{lee2020anymalchallengeterrain, dao2022unsensedloads, siekmann2021stairs}.
On Digit, it has enabled hardware transfer of box loco-manipulation skills~\cite{dao2023simtoreal, kim2026hanoi}.
A related line conditions the policy on the dynamics parameters~\cite{yu2017uposi} or on a learned latent encoding of them~\cite{kumar2021rma}, either of which must be estimated online at deployment.
We do not propose a new DR scheme.
Our concern is preserving an existing one.
A skill trained on the WBC experiences the WBC's DR during training, but a skill trained on an FBC experiences it only if the FBC reproduces it.
We therefore condition the Mimic FBC, not the skill controller, on the DR parameters.
These parameters are known in simulation, so nothing needs to be estimated, and the skill controller never observes them.

%%%%%%%%%%%%%%%%%%%%%%%%%%%%%%%%%%%%%%%%%%%%%%%%%%%%%%%%%%%%%%%%%%%%%%%%%%%%%%%%
\section{Problem Formulation}
\label{sec:problem}

We formulate skill learning as hierarchical RL with a frozen low-level controller.
Because the low-level controller is frozen during skill training, it and the robot model together form the skill controller's environment.
On a humanoid, this environment is expensive to simulate because of the legs, which the skill controller neither observes nor commands directly.
We seek a cheaper environment, defined over the upper body alone, that is equivalent from the skill controller's point of view.
We first formalize skill training on the whole-body model, then its counterpart on the floating-base model, and then the problem of making the two equivalent.

\subsection{Skill Training on the Whole-Body Model}
\label{sec:problem:whole}

The whole-body model $\mathcal{M}_{\mathit{WB}}$ is the simulation model of the full robot, with state $\mathbf{x} = (\mathbf{x}^{\mathit{UB}}, \mathbf{x}^{\mathit{LB}})$.
The upper-body state $\mathbf{x}^{\mathit{UB}}$ contains the arm joint positions and velocities and the torso pose and velocity.
The lower-body state $\mathbf{x}^{\mathit{LB}}$ contains the leg joint positions and velocities and the foot contacts.
At each 50\,Hz control step $t$, a low-level controller outputs $\mathbf{a}_t$, which sets the targets of a 2\,kHz PD controller that drives the motor torques.
The model then evolves as
\begin{equation}
    \mathbf{x}_{t+1} \sim P_{\mathit{WB}}(\cdot \mid \mathbf{x}_t, \mathbf{a}_t;\, \phi, \mathbf{f}^{\mathit{ee}}_t).
    \label{eq:whole-dynamics}
\end{equation}
$P_{\mathit{WB}}$ is the transition distribution of the physics simulator for $\mathcal{M}_{\mathit{WB}}$.
It is not a learned model.
We drop the time index where it is clear from context.
Here $\phi \sim p(\phi)$ is the DR state, sampled once per episode.
It contains over 200 physical parameters.
Skills trained under this DR on this robot have transferred to hardware, both as standalone policies~\cite{dao2023simtoreal} and on top of the WBC~\cite{kim2026hanoi}.
We therefore treat skill training on the whole-body model under $p(\phi)$ as the target setting, and skill training on the floating-base model as sim-to-sim transfer to it.
$\mathbf{f}^{\mathit{ee}}$ is the end-effector force, the external force at the hands.
During skill training it arises from contact with the box.

The WBC $\pi_{\mathit{WBC}}$ is the low-level controller on $\mathcal{M}_{\mathit{WB}}$.
It exposes a \emph{floating-base interface}, through which it receives a command
\begin{equation}
    \mathbf{c} = (\mathbf{q}^{\mathit{arm}}, \mathbf{u}^{\mathit{root}}), \qquad
    \mathbf{u}^{\mathit{root}} = (v^x, v^y, w, b^x, b^y, b^h),
    \label{eq:command}
\end{equation}
made up of arm joint targets $\mathbf{q}^{\mathit{arm}}$ and a root command $\mathbf{u}^{\mathit{root}}$.
The root command specifies forward velocity $v^x$, lateral velocity $v^y$, turn rate $w$, torso roll $b^x$, torso pitch $b^y$, and torso height $b^h$.
Given the command and its whole-body proprioception $\mathbf{o}_{\mathit{WBC}}$, the WBC outputs $\mathbf{a} = (\Delta\mathbf{q}^{\mathit{arm}}, \mathbf{q}^{\mathit{leg}}) = \pi_{\mathit{WBC}}(\mathbf{o}_{\mathit{WBC}}, \mathbf{c})$.
The arm PD targets are $\mathbf{q}^{\mathit{arm}} + \Delta\mathbf{q}^{\mathit{arm}}$, where $\Delta\mathbf{q}^{\mathit{arm}}$ is a learned residual.
The leg PD targets $\mathbf{q}^{\mathit{leg}}$ are set directly.
The WBC is trained once under DR to track commands and is frozen thereafter.
It handles balance, foot placement, and whole-body coordination, which the command leaves unspecified.
Its tracking is imperfect.
It lags behind changes in the root command, and under heavy loads it can take recovery steps that depart from the command entirely.
The learned controllers in this paper are recurrent, so each also depends on its observation history.

A skill controller $\pi_{\mathit{skill}}$ sits on top of the frozen WBC and outputs $\mathbf{c}$ at each step.
It observes
\begin{equation}
    \mathbf{o}_{\mathit{skill}} = \big(h(\mathbf{x}^{\mathit{UB}}), \mathbf{z}\big),
    \label{eq:skill-obs}
\end{equation}
where $h$ extracts upper-body proprioception and $\mathbf{z}$ contains task signals such as box pose.
The skill controller does not observe $\mathbf{x}^{\mathit{LB}}$, $\phi$, or $\mathbf{f}^{\mathit{ee}}$.
Training maximizes the expected return under DR,
\begin{equation}
    J_{\mathit{WB}}(\pi_{\mathit{skill}}) = \mathbb{E}_{\phi \sim p(\phi)}\Big[\textstyle\sum_t r_t\Big],
    \label{eq:whole-objective}
\end{equation}
where the task reward $r_t$ and the task episode distribution are specific to each skill.
We write $\pi_{\mathit{skill}}^{\mathit{WB}}$ for a skill controller trained this way.
Every step of this training simulates $P_{\mathit{WB}}$, and the legs dominate its cost.

\subsection{Skill Training on the Floating-Base Model}
\label{sec:problem:floating}

The skill controller acts only through $\mathbf{c}$ and observes the robot only through $\mathbf{x}^{\mathit{UB}}$.
Its training therefore needs only dynamics over $\mathbf{x}^{\mathit{UB}}$ that respond to commands as the WBC on $\mathcal{M}_{\mathit{WB}}$ would.
The floating-base model $\mathcal{M}_{\mathit{FB}}$ removes the legs and frees the torso as a rigid body supported by simulation-only forces and torques.
Its state is the upper-body state $\mathbf{x}^{\mathit{UB}}$ alone.
Only the upper-body subset $\phi^{\mathit{UB}} \subset \phi$ of the DR state affects it.
It evolves as
\begin{equation}
    \mathbf{x}^{\mathit{UB}}_{t+1} \sim P_{\mathit{FB}}(\cdot \mid \mathbf{x}^{\mathit{UB}}_t, \mathbf{a}_{\mathit{FBC},\,t};\, \phi^{\mathit{UB}}, \mathbf{f}^{\mathit{ee}}_t).
    \label{eq:floating-dynamics}
\end{equation}
$P_{\mathit{FB}}$ is the same physics simulator, applied to $\mathcal{M}_{\mathit{FB}}$.
An FBC $\pi_{\mathit{FBC}}$ maps the same command $\mathbf{c}$ to $\mathbf{a}_{\mathit{FBC}} = (\Delta\mathbf{q}^{\mathit{arm}}, \tilde{\mathbf{u}}^{\mathit{root}})$.
Like the WBC, it outputs an arm residual $\Delta\mathbf{q}^{\mathit{arm}}$.
In place of leg PD targets, it outputs root PD targets $\tilde{\mathbf{u}}^{\mathit{root}}$, which a floating-base PD controller tracks with the simulation-only forces and torques.

Because $\mathbf{o}_{\mathit{skill}}$ depends on the robot only through $\mathbf{x}^{\mathit{UB}}$, the same skill controller runs unchanged on either model.
This has one consequence for deployment.
The torso height $b^h$ is part of $\mathbf{x}^{\mathit{UB}}$ and is read directly from the simulator.
On the whole-body robot it would otherwise be inferred from the leg state, which the skill controller does not observe.
On hardware it must therefore be estimated from leg kinematics or with a learned height predictor.

Skill training on the floating-base model produces
\begin{equation}
    \pi_{\mathit{skill}}^{\mathit{FB}} \in \arg\max_{\pi_{\mathit{skill}}} J_{\mathit{FB}}(\pi_{\mathit{skill}}; \pi_{\mathit{FBC}}),
    \label{eq:floating-objective}
\end{equation}
where $J_{\mathit{FB}}$ is the return of \eqref{eq:whole-objective} with $\mathcal{M}_{\mathit{FB}}$ and $\pi_{\mathit{FBC}}$ in place of $\mathcal{M}_{\mathit{WB}}$ and $\pi_{\mathit{WBC}}$.
The skill is then deployed with $\pi_{\mathit{WBC}}$ on $\mathcal{M}_{\mathit{WB}}$ without retraining.
We want $J_{\mathit{WB}}(\pi_{\mathit{skill}}^{\mathit{FB}})$ to approach $J_{\mathit{WB}}(\pi_{\mathit{skill}}^{\mathit{WB}})$.
This formulation covers skills whose success can be expressed through the floating-base interface.
It does not cover skills that require precise control of the legs.

\subsection{Matching the Floating-Base Dynamics}
\label{sec:problem:matching}

The skill controller is optimized for $J_{\mathit{FB}}$ but judged by $J_{\mathit{WB}}$.
We compare the two environments through the upper-body trajectories $\tau^{\mathit{UB}} = \mathbf{x}^{\mathit{UB}}_{t_0:T}$ they produce for the same inputs.
The WBC induces the distribution
\begin{equation}
    p_{\mathit{WB}}\big(\tau^{\mathit{UB}} \mid \mathbf{x}_{t_0}, \mathbf{c}_{t_0:T}, \mathbf{f}^{\mathit{ee}}_{t_0:T}, \phi\big),
    \label{eq:whole-traj}
\end{equation}
and an FBC induces
\begin{equation}
    p_{\mathit{FB}}\big(\tau^{\mathit{UB}} \mid \mathbf{x}^{\mathit{UB}}_{t_0}, \mathbf{c}_{t_0:T}, \mathbf{f}^{\mathit{ee}}_{t_0:T}, \phi\big).
    \label{eq:floating-traj}
\end{equation}
If $p_{\mathit{FB}}$ matches $p_{\mathit{WB}}$ for the commands and end-effector forces a skill encounters, the skill experiences the same environment on both models, and $J_{\mathit{FB}} \approx J_{\mathit{WB}}$.
An FBC should therefore be designed so that $p_{\mathit{FB}}$ matches $p_{\mathit{WB}}$.
The target is the WBC's actual response, including its deviations from the command, rather than the commanded motion.
The match must also hold across $p(\phi)$ and across the commands and forces that skills will produce.
These are not known when the FBC is built, since skills are trained afterwards.
The inputs used to build an FBC must therefore cover them broadly (Section~\ref{sec:method:eeforce}).

We consider two FBCs.
The Direct FBC is a baseline given by a fixed map $\tilde{\mathbf{u}}^{\mathit{root}} = g(\mathbf{u}^{\mathit{root}})$ with $\Delta\mathbf{q}^{\mathit{arm}} = \mathbf{0}$.
It ignores $\phi$ and $\mathbf{f}^{\mathit{ee}}$.
It matches $p_{\mathit{WB}}$ only when the WBC tracks the root commands accurately.
The Mimic FBC is a learned policy
\begin{equation}
    \mathbf{a}_{\mathit{FBC}} = \pi_{\mathit{FBC}}^{\mathit{Mimic}}\big(\mathbf{x}^{\mathit{UB}}, \mathbf{c}, \mathbf{f}^{\mathit{ee}}, \mathrm{Enc}(\phi)\big),
    \label{eq:mimic}
\end{equation}
where $\mathrm{Enc}$ is a learned encoder of the DR state.
It observes the true upper-body state and the end-effector force.
These signals are available only in simulation, which is acceptable because the Mimic FBC is never deployed.
We train it with RL by trajectory alignment (Section~\ref{sec:method:training}).

Exact matching is not always possible.
The WBC's distribution \eqref{eq:whole-traj} is conditioned on the full state, including $\mathbf{x}^{\mathit{LB}}_{t_0}$, while \eqref{eq:floating-traj} is conditioned on $\mathbf{x}^{\mathit{UB}}_{t_0}$ alone.
When the upper-body motion depends on leg state that cannot be predicted from the history of $\mathbf{x}^{\mathit{UB}}$ and $\mathbf{c}$, no FBC can reproduce it.

%%%%%%%%%%%%%%%%%%%%%%%%%%%%%%%%%%%%%%%%%%%%%%%%%%%%%%%%%%%%%%%%%%%%%%%%%%%%%%%%
\section{Background: the Masked Humanoid Controller}
\label{sec:background}

Our WBC $\pi_{\mathit{WBC}}$ is the Masked Humanoid Controller (MHC)~\cite{dugar2025mhc}, an LSTM policy for the Digit V3 humanoid.
The MHC accepts a masked motion directive that can specify target joint angles, root motion, or both.
We use only the mode in which the directive is the command $\mathbf{c}$ of \eqref{eq:command} with every root dimension active.
The MHC paper calls $\mathbf{u}^{\mathit{root}}$ the locomotion directive.
The MHC was trained on a library of arm motions paired with random root commands.
Its DR distribution $p(\phi)$ covers link inertias, center-of-mass locations, joint damping, ground slope and friction, strut stiffness, encoder noise, torque efficiency and delay, solver reference parameters, and external torso perturbations~\cite{vanmarum2024saw, dugar2025mhc}.

%%%%%%%%%%%%%%%%%%%%%%%%%%%%%%%%%%%%%%%%%%%%%%%%%%%%%%%%%%%%%%%%%%%%%%%%%%%%%%%%
\section{Floating-Base Controllers}
\label{sec:method}

An FBC replaces $\pi_{\mathit{WBC}}$ and $\mathcal{M}_{\mathit{WB}}$ with $\pi_{\mathit{FBC}}$ and $\mathcal{M}_{\mathit{FB}}$ during skill training (Section~\ref{sec:problem:floating}).
This section describes our floating-base model, the Direct FBC baseline, and the learned Mimic FBC, all instantiated on Digit V3.

\subsection{Floating-Base Model}
\label{sec:method:floatingbase}

We construct $\mathcal{M}_{\mathit{FB}}$ (Fig.~\ref{fig:overview}, green robots) by deleting the leg links, joints, and contact geometry from $\mathcal{M}_{\mathit{WB}}$.
A floating-base PD controller drives the freed torso toward the root PD targets $\tilde{\mathbf{u}}^{\mathit{root}} = (\delta x, \delta y, \delta\psi, \tilde b^x, \tilde b^y, \tilde b^h)$.
The first three are offsets in forward position, lateral position, and heading relative to the current torso pose.
Because they are relative, they directly set the PD error for those degrees of freedom.
The last three are absolute targets for torso roll, pitch, and height, matching their counterparts in $\mathbf{u}^{\mathit{root}}$.
Its gains and force and torque limits are tuned so the torso accelerates and decelerates within the WBC's operating envelope.
The supporting forces and torques model no physical mechanism.
They need only reproduce the torso motion the WBC would produce.
The arms are driven by joint PD controllers exactly as in $\mathcal{M}_{\mathit{WB}}$.
Without the legs, $\mathcal{M}_{\mathit{FB}}$ has no ground contact and no leg dynamics.
These are the two largest contributors to the cost of simulating $P_{\mathit{WB}}$, so $P_{\mathit{FB}}$ is substantially cheaper.

\subsection{Direct FBC}
\label{sec:method:direct}

The Direct FBC sets $\tilde{\mathbf{u}}^{\mathit{root}} = g(\mathbf{u}^{\mathit{root}})$ and $\Delta\mathbf{q}^{\mathit{arm}} = \mathbf{0}$.
The map $g$ converts the commanded velocities and turn rate into position and heading offsets, and copies roll, pitch, and height from $\mathbf{u}^{\mathit{root}}$.
It is hand-tuned to align the resulting torso velocities with the WBC's across its operating range.
The skill controller thus commands its own torso, subject only to the gains and limits of the floating base.
No network is queried besides the skill controller, so the Direct FBC is the cheaper of our two FBCs.
It is also idealized.
It ignores $\phi$ and $\mathbf{f}^{\mathit{ee}}$ and reproduces none of the WBC's latency, tracking error, or stumbling.

\begin{figure}[t]
\centering
\includegraphics[width=\columnwidth]{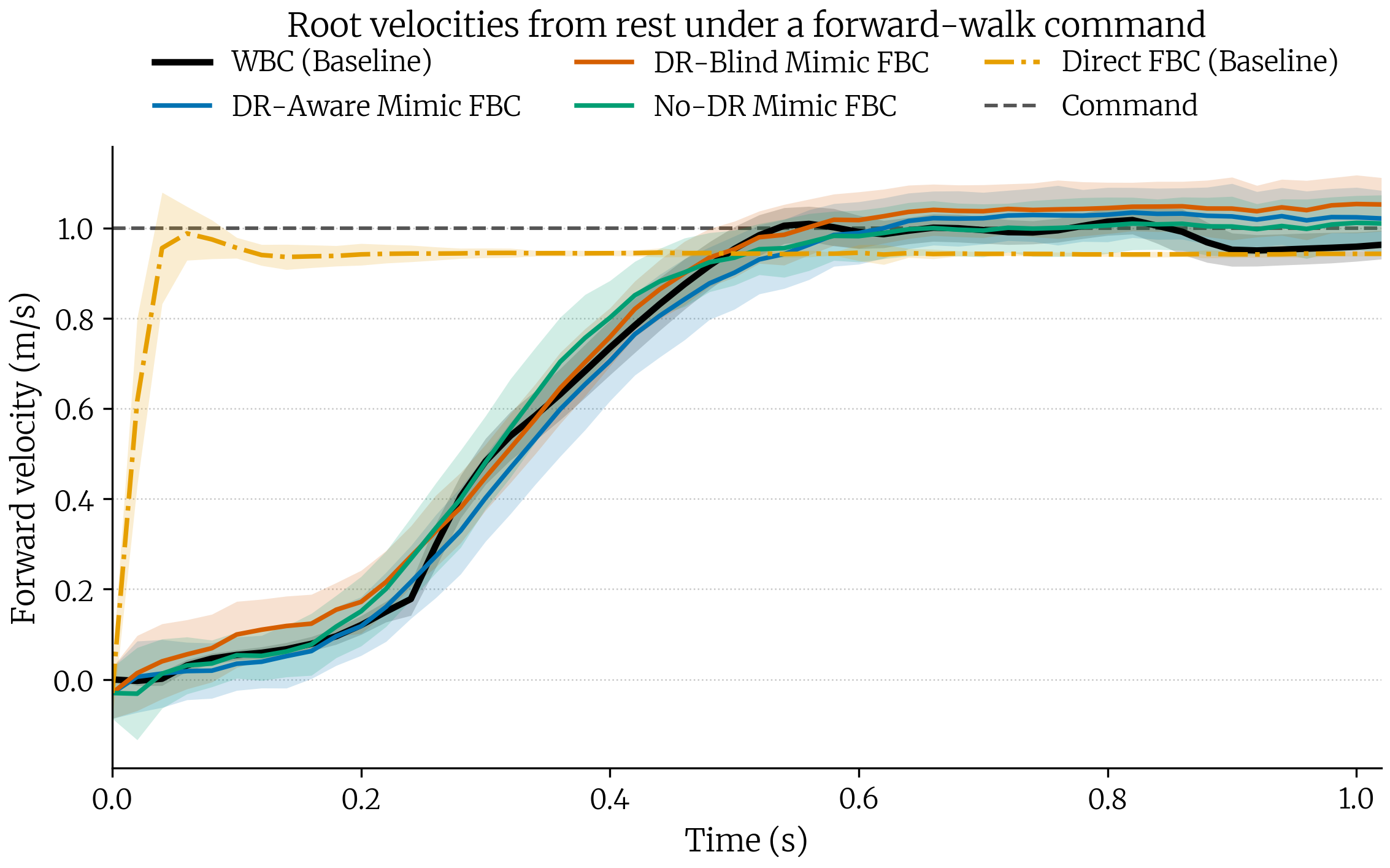}
\caption{Forward root velocity from rest under a 1\,m/s forward-walk command, for the WBC, the Mimic FBC variants (Section~\ref{sec:experiments:setup}), and the Direct FBC.
The Mimic FBC variants reproduce the WBC's gradual ramp-up.
The Direct FBC reaches the commanded speed almost immediately.
Its slight steady-state shortfall reflects its hand-tuned mapping from root commands to root PD targets.
Shaded regions: standard deviation over evaluations.}
\label{fig:rootvel}
\end{figure}

No WBC tracks its root commands perfectly, so the Direct FBC never matches $p_{\mathit{WB}}$ exactly.
What matters is whether the mismatch involves deviations the skill controller must account for in order to succeed.
Fig.~\ref{fig:rootvel} shows an example deviation, but one that we find does not matter for our tasks.
Starting from rest, the WBC takes about half a second to reach a commanded forward speed, while the Direct FBC reaches it almost immediately.
Skill controllers trained on the Direct FBC never see this lag, yet still succeed on the WBC in our stepping tasks.
In our standing tasks, the relevant deviation is a recovery step, which is itself a task failure.
Whether the WBC is driven to take one depends on how the skill controller handles the box, so the skill controller must experience these stumbles during training.
The Direct FBC never produces them, motivating the Mimic FBC.

\subsection{Mimic FBC Architecture and Observations}
\label{sec:method:policy}

The Mimic FBC $\pi_{\mathit{FBC}}^{\mathit{Mimic}}$ of \eqref{eq:mimic} is an LSTM, like the WBC it imitates.
It observes the upper-body state $\mathbf{x}^{\mathit{UB}}$, including the true torso height and linear velocity.
The WBC estimates these from leg proprioception.
The Mimic FBC cannot, because $\mathcal{M}_{\mathit{FB}}$ has no legs, so it reads them from the simulator.
It also observes $\mathbf{f}^{\mathit{ee}}$ (Section~\ref{sec:method:eeforce}) and, in our main variant, the DR embedding $\mathrm{Enc}(\phi)$ (Section~\ref{sec:method:drcond}).
Its output $\mathbf{a}_{\mathit{FBC}} = (\Delta\mathbf{q}^{\mathit{arm}}, \tilde{\mathbf{u}}^{\mathit{root}})$ moves the arms and steers the torso to imitate the WBC.

\subsection{Training by Trajectory Alignment}
\label{sec:method:training}

We train $\pi_{\mathit{FBC}}^{\mathit{Mimic}}$ by trajectory alignment so that $p_{\mathit{FB}}$ matches $p_{\mathit{WB}}$ (Fig.~\ref{fig:overview}, panel~1).
\begin{enumerate}
    \item \textbf{Target collection.}
    We roll out $\pi_{\mathit{WBC}}$ on $\mathcal{M}_{\mathit{WB}}$ for $N\!=\!4{,}096$ episodes.
    Each episode samples $\phi \sim p(\phi)$, a random arm motion from the WBC's training library, a random sequence of root commands, and randomized end-effector forces (Section~\ref{sec:method:eeforce}).
    We record the target trajectory $(\bar{\mathbf{x}}^{\mathit{UB}}_t, \mathbf{c}_t, \mathbf{f}^{\mathit{ee}}_t)_{t=0}^{T}$ together with $\phi$.
    \item \textbf{Mimic FBC rollout.}
    We sample a target trajectory and a start step $t_0$.
    We reset $\mathcal{M}_{\mathit{FB}}$ to $\mathbf{x}^{\mathit{UB}}_{t_0} = \bar{\mathbf{x}}^{\mathit{UB}}_{t_0}$ and apply $\phi^{\mathit{UB}}$.
    We then replay $\mathbf{c}_{t_0:T}$ and $\mathbf{f}^{\mathit{ee}}_{t_0:T}$ while $\pi_{\mathit{FBC}}^{\mathit{Mimic}}$ acts.
    The WBC's actions are not replayed.
    \item \textbf{Alignment reward.}
    At each step, $\pi_{\mathit{FBC}}^{\mathit{Mimic}}$ receives
    \begin{equation}
        r^{\mathit{Mimic}}_t = \textstyle\sum_k w_k \exp\!\big(-\alpha_k\, d_k(\mathbf{x}^{\mathit{UB}}_t, \bar{\mathbf{x}}^{\mathit{UB}}_t)\big) + r^{\mathit{reg}}_t,
        \label{eq:align-reward}
    \end{equation}
    where $d_k$ is the error in component $k$ of the upper-body state.
    The components are the arm joint angles and velocities, the torso position and orientation, and the torso linear and angular velocity.
    The term $r^{\mathit{reg}}_t$ contains regularization terms for stability, which we omit for brevity.
\end{enumerate}
The objective is imitation of the WBC, not optimal tracking of the root command.
If the WBC stumbles, lags, or drifts under some $\phi$, the Mimic FBC is trained to stumble, lag, and drift in the same way.
We optimize $\pi_{\mathit{FBC}}^{\mathit{Mimic}}$ with PPO~\cite{schulman2017proximal}.
We use RL rather than supervised regression because there are no action labels for $\tilde{\mathbf{u}}^{\mathit{root}}$.
The WBC moves the torso through its leg targets $\mathbf{q}^{\mathit{leg}}$, which have no counterpart in $\mathcal{M}_{\mathit{FB}}$.
Trajectory alignment requires only state targets.
Because $\pi_{\mathit{FBC}}^{\mathit{Mimic}}$ is trained on its own rollouts, it also learns on its own closed-loop state distribution, which avoids the compounding error of behavior cloning.

\subsection{Transferring the Full-Body DR Distribution}
\label{sec:method:drcond}

A Mimic FBC trained only at nominal parameters $\phi_0$ would imitate the WBC only at $\phi_0$.
On $\mathcal{M}_{\mathit{FB}}$, the skill controller would then experience only the direct effect of $\phi^{\mathit{UB}}$ on the upper body.
It would miss how the WBC's own behavior changes with the rest of $\phi$, which is the larger effect.

We therefore collect target trajectories under $\phi \sim p(\phi)$, which our ablations show is essential (Section~\ref{sec:experiments:performance}).
We additionally condition $\pi_{\mathit{FBC}}^{\mathit{Mimic}}$ on $\mathrm{Enc}(\phi)$, which gives a modest further improvement.
The encoder $\mathrm{Enc}$ is a small MLP that compresses the over 200 parameters of $\phi$ to a 32-dimensional latent.
During Mimic FBC training, $\phi$ is the DR state of the target trajectory.
During skill training, we sample $\phi \sim p(\phi)$, apply $\phi^{\mathit{UB}}$ to $\mathcal{M}_{\mathit{FB}}$, and feed $\mathrm{Enc}(\phi)$ to $\pi_{\mathit{FBC}}^{\mathit{Mimic}}$.
The skill controller never observes $\phi$.
It still experiences an FBC whose randomization tracks that of the WBC.
In terms of \eqref{eq:floating-traj}, conditioning lets $p_{\mathit{FB}}$ depend on all of $\phi$ rather than averaging over the components that do not affect $\mathcal{M}_{\mathit{FB}}$.

\subsection{Covering Deviations from Root Commands: End-Effector Perturbations}
\label{sec:method:eeforce}

A Mimic FBC can reproduce only the behaviors its target trajectories contain, so those trajectories must cover the ways the WBC deviates from its root commands in the tasks of interest.
Ideally these behaviors already lie within the WBC's own training distribution, but the deviations that matter for our standing tasks do not.
Our WBC tracks the root commands accurately while holding a sufficiently light box, but under heavier loads it can tip forward and stumble into recovery steps, depending on the commands it receives.
Its training library consists of free-space arm motions, so rollouts under its training conditions never exhibit these load-induced behaviors.

Leaving them out also corrupts the Mimic FBC under light loads.
Held-box weight tilts the Mimic FBC's torso forward.
The imitation policy interprets the resulting forward lean as evidence that the underlying WBC must be stepping forward to recover.
The Mimic FBC then drifts forward when commanded to stand, even under loads the WBC handles without stepping.
The qualitative symptom ``walks forward when told to stand'' masks an inference error.
The Mimic FBC's job is to reproduce WBC behavior, and out-of-distribution contact at the hands corrupts its estimate of what the corresponding WBC behavior is.

There are two ways to bring these behaviors into the target data: induce them with a task-agnostic perturbation during target collection, or collect targets from task-specific rollouts.
We take the first route, and a simple choice proved sufficient.
We sample $\mathbf{f}^{\mathit{ee}}$ as randomized downward forces at the hands.
The same force sequence acts on $\mathcal{M}_{\mathit{WB}}$ during target collection and on $\mathcal{M}_{\mathit{FB}}$ when it is replayed during Mimic FBC training.
The Mimic FBC thus learns how the WBC responds to sustained loads at the hands.
When a skill controller later holds a box, the Mimic FBC has already learned how the WBC responds to its weight.
We also include $\mathbf{f}^{\mathit{ee}}$ in the Mimic FBC's observation \eqref{eq:mimic}.
In principle, the Mimic FBC could infer $\mathbf{f}^{\mathit{ee}}$ from its effect on $\mathbf{x}^{\mathit{UB}}$ over time.
Observing it directly simplifies the imitation problem and removes the delay of such inference.
During skill training, $\mathbf{f}^{\mathit{ee}}$ arises from contact with the box and reaches $\pi_{\mathit{FBC}}^{\mathit{Mimic}}$ through the same channel.
The current implementation uses vertical forces only.
Extending it to arbitrary 3-D force directions is straightforward and left to future work.

Task-specific data is fully compatible with this method and could supplement the perturbations where they fall short, but forgoing it keeps the Mimic FBC task-agnostic.
The Mimic FBC does not see boxes or know what task the skill controller is solving.
It sees only $\mathbf{f}^{\mathit{ee}}$.
The same trained Mimic FBC is reused across all four of our box-manipulation skills.

%%%%%%%%%%%%%%%%%%%%%%%%%%%%%%%%%%%%%%%%%%%%%%%%%%%%%%%%%%%%%%%%%%%%%%%%%%%%%%%%
\section{Experiments}
\label{sec:experiments}

We evaluate the Direct FBC and the Mimic FBC for the Digit V3 humanoid on four box-manipulation skills, grouped into stepping and standing tasks.
All models are simulated with the MuJoCo physics engine~\cite{todorov2012mujoco}, and the GPU measurements use its GPU implementation, MuJoCo Warp~\cite{mujocowarp2025}.
Every skill controller, however it was trained, is evaluated with $\pi_{\mathit{WBC}}$ on $\mathcal{M}_{\mathit{WB}}$ under $\phi \sim p(\phi)$.
Both the WBC and box skills trained on top of it in this setting have been demonstrated to transfer to hardware~\cite{dugar2025mhc, kim2026hanoi}.
It therefore serves as our proxy for the real robot.

\subsection{Setup}
\label{sec:experiments:setup}

\paragraph{Skills} We train a separate skill controller for each of four skills, two standing and two stepping:
\begin{itemize}
    \item \textbf{Pick up box} (standing): grasp a box resting on a table in front and lift it up.
    \item \textbf{Put down box} (standing): starting holding a box, lower it to a target placement on a table in front.
    \item \textbf{Go to target} (stepping): navigate to a target position and heading without a box.
    \item \textbf{Carry box to target} (stepping): navigate to a target position and heading while carrying a box.
\end{itemize}
In the standing tasks, any step or tipover counts as a task failure, even one that successfully keeps the robot from falling; in the stepping tasks, the WBC may step freely.
In all tasks involving a box, the box's dimensions and weight (2--10\,kg) are randomized each episode, as are the table's position and orientation in the standing tasks.
Together these compose into general box-rearrangement behavior.
Box throwing and pushing are out of scope (Section~\ref{sec:limitations}).

\paragraph{Skill controller architecture} Each skill controller $\pi_{\mathit{skill}}$ is an LSTM trained with PPO~\cite{schulman2017proximal}.
It observes $\mathbf{o}_{\mathit{skill}}$ of \eqref{eq:skill-obs}, where $\mathbf{z}$ contains the box pose and target, and outputs the command $\mathbf{c}$.
The same architecture and observation set are used with every low-level controller.

\paragraph{Low-level controller configurations} We compare five low-level controllers used during skill-controller training, all evaluated on the same target WBC at test time:
\begin{itemize}
    \item \textbf{WBC (Baseline)}.
    The skill controller is trained with $\pi_{\mathit{WBC}}$ on $\mathcal{M}_{\mathit{WB}}$ under $\phi \sim p(\phi)$.
    This is the slowest configuration and the upper bound on realism.
    \item \textbf{Direct FBC (Baseline)}.
    The skill controller is trained on $\mathcal{M}_{\mathit{FB}}$ with $\tilde{\mathbf{u}}^{\mathit{root}} = g(\mathbf{u}^{\mathit{root}})$ under $\phi \sim p(\phi)$.
    \item \textbf{DR-Aware Mimic FBC} (ours).
    $\pi_{\mathit{FBC}}^{\mathit{Mimic}}$ is trained on targets collected under $\phi \sim p(\phi)$ and observes $\mathrm{Enc}(\phi)$.
    \item \textbf{DR-Blind Mimic FBC}.
    The same, but $\pi_{\mathit{FBC}}^{\mathit{Mimic}}$ does not observe $\mathrm{Enc}(\phi)$.
    \item \textbf{No-DR Mimic FBC}.
    $\pi_{\mathit{FBC}}^{\mathit{Mimic}}$ is trained on targets collected at $\phi_0$ and does not observe $\mathrm{Enc}(\phi)$.
    Its skill controller is also trained at $\phi_0$.
\end{itemize}
All Mimic FBC variants are trained with sampled $\mathbf{f}^{\mathit{ee}}$ perturbations (Section~\ref{sec:method:eeforce}).
Skill controllers on every Mimic FBC variant except No-DR are trained under $\phi \sim p(\phi)$.

\paragraph{Metrics} We report (i) the \emph{failure rate} of each trained skill controller with $\pi_{\mathit{WBC}}$ on $\mathcal{M}_{\mathit{WB}}$ under $\phi \sim p(\phi)$, as the mean and standard error over evaluation episodes, which serves as our proxy for the real world; (ii) the \emph{simulation cost per policy step} of each low-level controller and its robot model, as wall time on two CPUs (an AMD Ryzen 9 5900X, single-threaded and hyperthreaded, and an Intel Xeon Silver 4114, single-threaded) and two GPUs (NVIDIA RTX 3060 and A40), and as CPU instruction count; and (iii) for the Pick up box task, the \emph{hand error}, the distance of the hands from the hand-coded reference trajectory that the skill controller is rewarded for tracking.

\subsection{Task Performance}
\label{sec:experiments:performance}

\begin{figure}[t]
\centering
\includegraphics[width=\columnwidth]{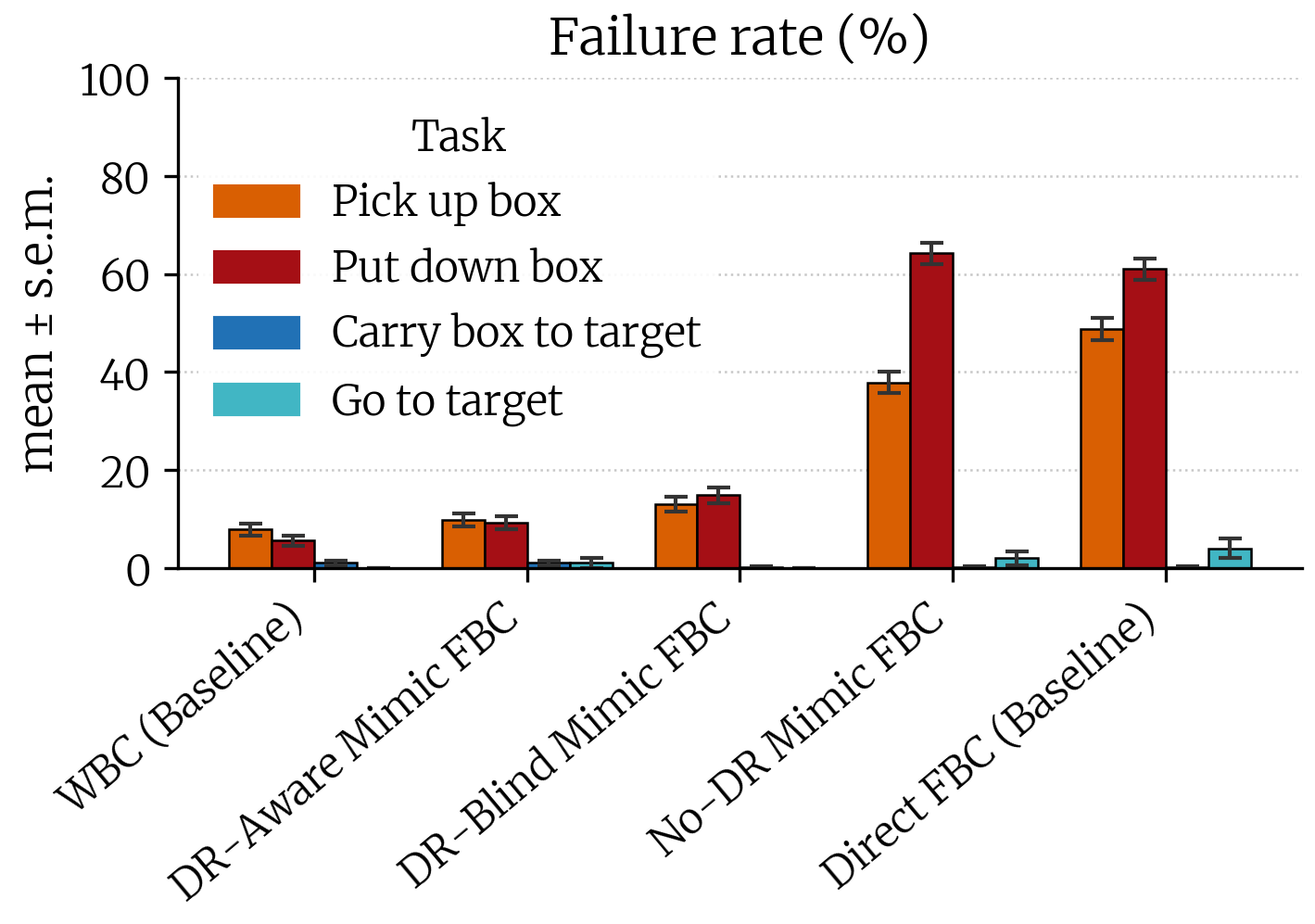}
\caption{Failure rate (mean $\pm$ s.e.m.\ over evaluation episodes) of skill controllers evaluated on the whole-body model under the WBC with DR, grouped by the low-level controller used during training.
Warm colors: standing tasks, where any step counts as failure; cool colors: stepping tasks.}
\label{fig:failure}
\end{figure}

Fig.~\ref{fig:failure} shows the failure rate of each skill controller on each task, grouped by the low-level controller it was trained on.

\paragraph{Stepping tasks---the Direct FBC suffices} On the Go to target and Carry box to target tasks, every configuration fails in at most 4.0\% of episodes, so the Mimic FBC offers little benefit over the Direct FBC.
Because the WBC can step freely to correct imbalance, its floating-base response follows the root commands closely, and the idealized torso of the Direct FBC is an accurate stand-in.
Given its simplicity and lowest simulation cost, the Direct FBC is the clear choice for these tasks.

\begin{figure}[t]
\centering
\includegraphics[width=\columnwidth]{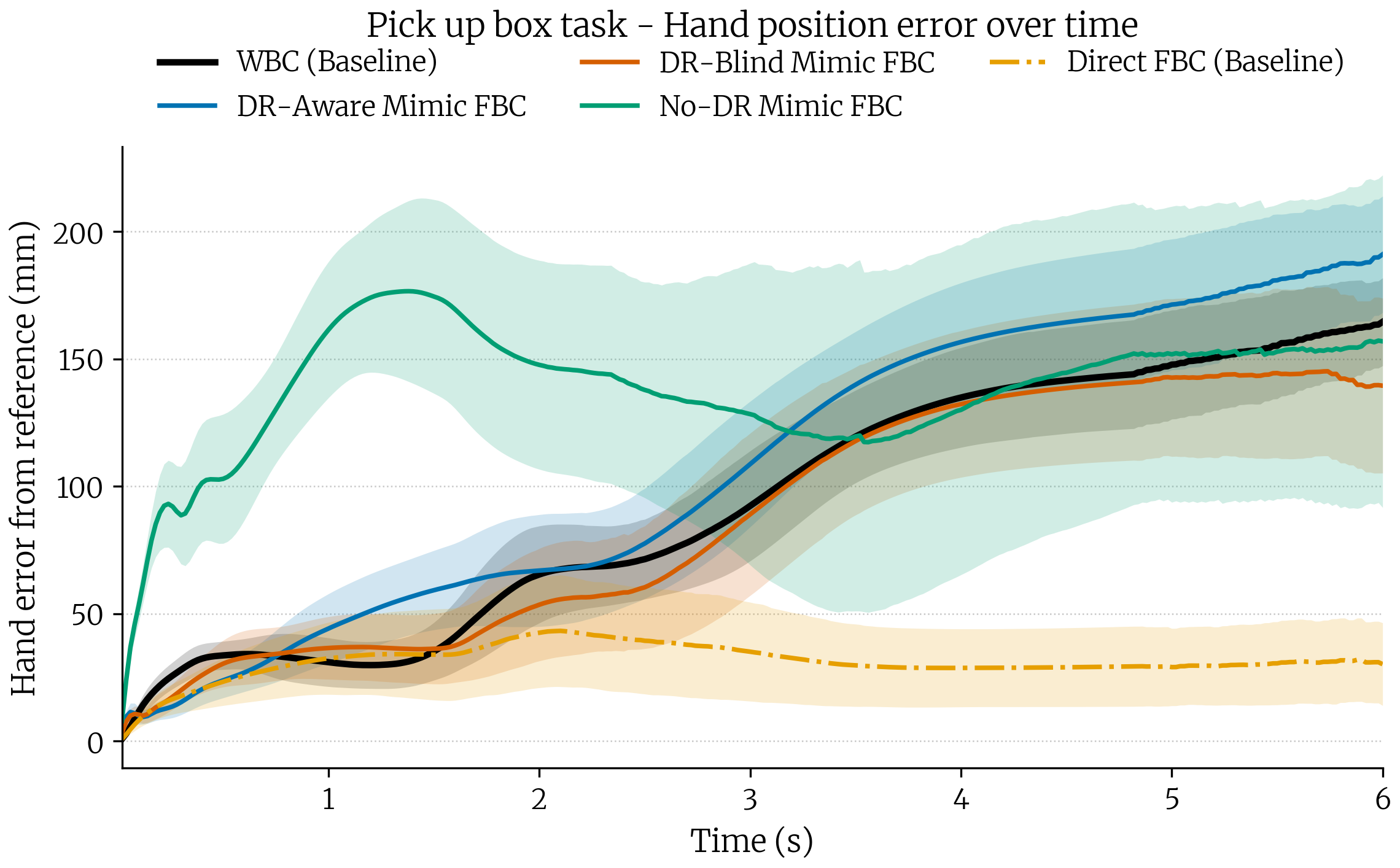}
\caption{Pick up box: hand position error from the hand-coded reference trajectory the skill controller is rewarded for tracking, evaluated under the WBC with DR.
Larger error indicates the skill controller sacrificing hand accuracy for balance.
Shaded regions: standard deviation over evaluations.
The No-DR Mimic FBC's high early error reflects its difficulty grasping the box under DR.}
\label{fig:handerror}
\end{figure}

\paragraph{Standing tasks---the Mimic FBC is required} On the Pick up box and Put down box tasks, skill controllers trained with the Direct FBC fail in 48.8\% and 61.0\% of episodes (Fig.~\ref{fig:failure}), against 7.8\% and 5.6\% for those trained on the WBC, despite training with DR.
Because the WBC deviates from the root commands here, these skill controllers learn idealized solutions that do not survive transfer to the WBC.
They hold and move the box in ways that tip the WBC into a stumble, which counts as failure.
Skill controllers trained on the DR-Aware Mimic FBC experience these stumbles during training and learn to avoid them, failing in 9.8\% and 9.2\% of episodes, close to the WBC baseline.
Fig.~\ref{fig:handerror} shows how.
On the Pick up box task, skill controllers trained on the WBC and on the DR-Aware and DR-Blind Mimic FBCs increasingly give up hand accuracy for balance over the course of the episode, while the one trained with the Direct FBC keeps its hands near the reference throughout, because it never experiences the need for that compromise.

\paragraph{Effect of DR conditioning} The DR-Blind Mimic FBC isolates the contribution of conditioning on $\phi$.
Its skill controllers fail in 13.0\% and 14.8\% of episodes on the standing tasks, about 1.5 times as often as those trained on the DR-Aware Mimic FBC.
This is a modest degradation, far smaller than that from removing DR altogether.
It is consistent with a Mimic FBC that cannot observe $\mathrm{Enc}(\phi)$ and so must average over the components of $\phi$ outside $\phi^{\mathit{UB}}$.
Its skill controllers therefore train on a narrower range of upper-body responses than they meet on the WBC.

\paragraph{Effect of full-body DR} The No-DR Mimic FBC and its skill controllers are trained only at $\phi_0$, so it reproduces only nominal WBC behavior.
Its skill controllers fail in 37.8\% and 64.2\% of episodes on the standing tasks, comparable to the Direct FBC, showing that training across the DR distribution is essential.
Its high hand error early in the Pick up box task (Fig.~\ref{fig:handerror}) reflects its difficulty grasping the box under DR.

\subsection{Training Cost}
\label{sec:experiments:cost}

\begin{figure}[t]
\centering
\includegraphics[width=\columnwidth]{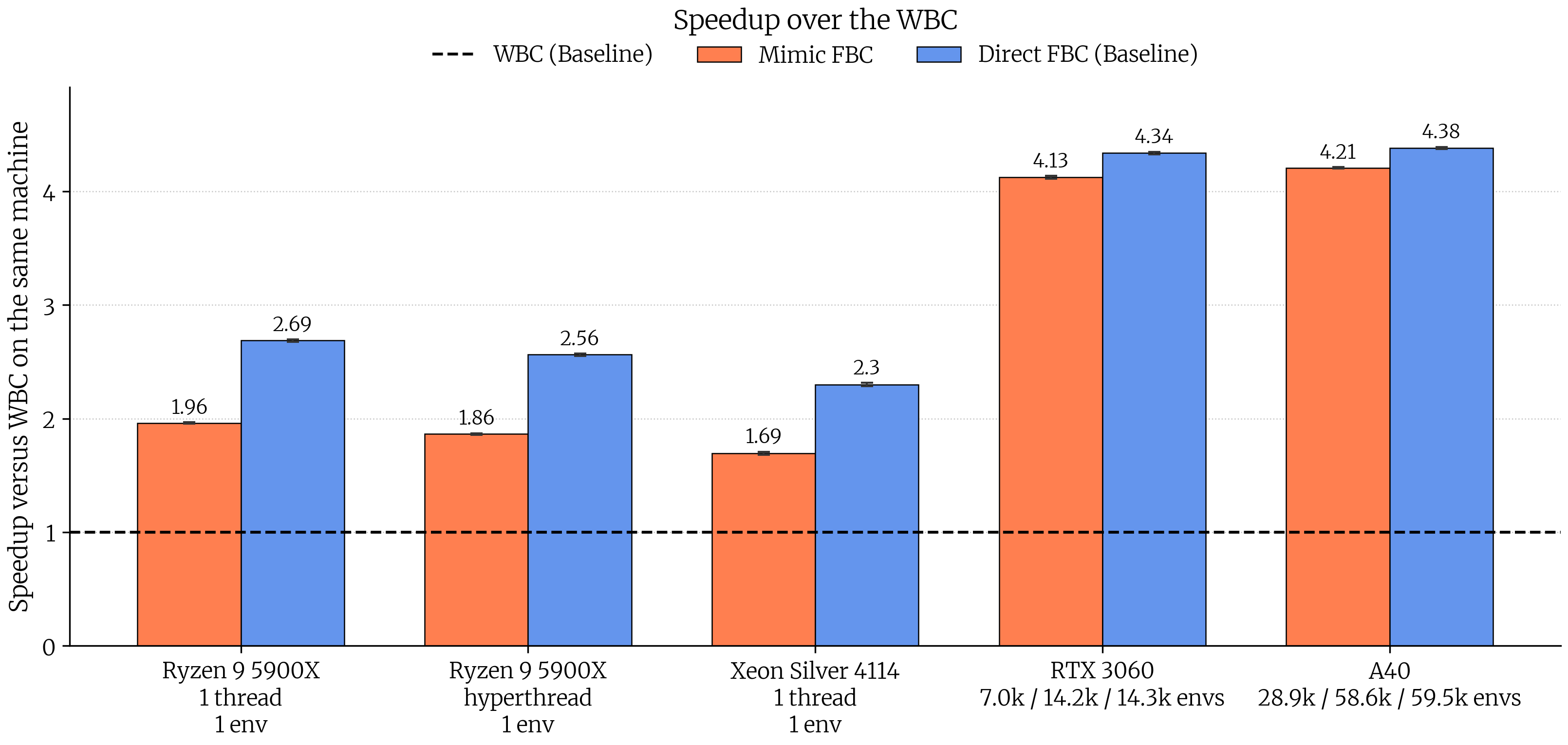}
\caption{Speedup in simulation time per policy step of the Mimic FBC and the Direct FBC over the WBC on the same machine, for two CPUs (one environment per thread) and two GPUs.
On the GPUs, the floating-base model also fits about twice as many parallel environments (listed as WBC / Mimic FBC / Direct FBC).
Only simulation is measured, since sampling dominates training time and optimization can run in parallel with it.
Full measurements are in Table~\ref{tab:speed}.}
\label{fig:speed}
\end{figure}

\begin{table*}[t]
\centering
\caption{Simulation Cost per Policy Step}
\label{tab:speed}
\begin{tabular}{l r r r r r r r r}
\toprule
 & & \multicolumn{3}{c}{CPU (ms/step)} & \multicolumn{2}{c}{RTX 3060} & \multicolumn{2}{c}{A40} \\
\cmidrule(lr){3-5} \cmidrule(lr){6-7} \cmidrule(lr){8-9}
Low-level & Instr. & Ryzen, & Ryzen, & Xeon, & & & & \\
controller & ($10^6$/step) & 1 thread & hyperthr. & 1 thread & \# envs & $\mu$s/step & \# envs & $\mu$s/step \\
\midrule
WBC (Baseline) & 74.8 & 9.63 & 10.29 & 28.99 & 7{,}000 & 73.4 & 28{,}925 & 37.9 \\
Mimic FBC & 49.3 & 4.91 & 5.52 & 17.12 & 14{,}187 & 17.8 & 58{,}560 & 9.0 \\
Direct FBC (Baseline) & 38.7 & 3.58 & 4.02 & 12.61 & 14{,}290 & 16.9 & 59{,}475 & 8.7 \\
\bottomrule
\end{tabular}
\end{table*}

Fig.~\ref{fig:speed} shows the speedup of the two FBCs over the WBC on five hardware configurations, and Table~\ref{tab:speed} gives the underlying measurements: CPU instructions per policy step, averaged across tasks; CPU wall time per policy step with one environment; and, on each GPU, the number of parallel environments and the batch wall time divided by that number, i.e., the time per policy step of one environment.
We report only simulation cost: sampling dominates training time, and depending on the implementation, policy optimization can run in parallel with sampling.
On CPU, with one environment per thread, the Mimic FBC is $1.7$--$2.0\times$ faster than the WBC and the Direct FBC $2.3$--$2.7\times$.
On GPU, the speedups grow to about $4.2\times$ and $4.4\times$, because the floating-base model also fits about twice as many parallel environments.
The Direct FBC is the cheaper of the two FBCs, since it queries no network besides the skill controller.

\paragraph{When the Mimic FBC pays off} The Mimic FBC's per-step speedup must be weighed against its up-front training cost.
The Mimic FBC is trained on the same floating-base model, queries a single network, and is trained for as many steps as each skill controller.
Training it therefore costs about as much as one skill-controller run with the Direct FBC.
It breaks even after $0.8$--$1.1$ skill-controller runs on CPU and about $0.3$ on GPU.
Its value grows with the number of times skill controllers are retrained, as in reward and hyperparameter iteration, and with the number of tasks that share it.
Amortized over our four skills, training the Mimic FBC and all four skill controllers reduces simulation time by $1.4$--$1.7\times$ on CPU and about $3.4\times$ on GPU relative to training the four skill controllers on the WBC.
The Direct FBC has no up-front cost.

%%%%%%%%%%%%%%%%%%%%%%%%%%%%%%%%%%%%%%%%%%%%%%%%%%%%%%%%%%%%%%%%%%%%%%%%%%%%%%%%
\section{Limitations and Future Work}
\label{sec:limitations}

Our results are simulation-only.
Neither FBC is deployable, as neither controls leg motors.
Both are strictly training-time accelerators, and trained skill controllers are deployed through the WBC.
The Direct FBC's map $g$ is hand-tuned.
Fitting it to WBC rollouts could remove its steady-state offset (Fig.~\ref{fig:rootvel}), though no fixed map can reproduce response-dependent deviations such as stumbles.
The Mimic FBC can reproduce the WBC's deviations only insofar as they are predictable from the history of $\mathbf{x}^{\mathit{UB}}$ and $\mathbf{c}$ (Section~\ref{sec:problem:matching}).
A stumble that depends on exactly where the feet are placed may not be, and handling this case is an open problem.
The $\mathbf{f}^{\mathit{ee}}$ perturbations are limited to vertical forces.
Extending them to arbitrary 3-D contact forces would broaden the class of object-interaction tasks the Mimic FBC supports.
Our four-skill suite covers reaching and carrying but excludes box throwing and pushing, which would stress the upper body in ways our current perturbation scheme does not cover.

%%%%%%%%%%%%%%%%%%%%%%%%%%%%%%%%%%%%%%%%%%%%%%%%%%%%%%%%%%%%%%%%%%%%%%%%%%%%%%%%
\section{Conclusion}
\label{sec:conclusion}

We showed that skill controllers for humanoid loco-manipulation can be trained on a floating-base model, where simulation-only forces and torques replace the legs.
They then transfer to the WBC, avoiding lower-body simulation cost during skill training.
The Direct FBC baseline, which passes root commands straight to the floating base, suffices when the WBC tracks those commands accurately.
For tasks where the skill controller must account for the WBC's deviations, we introduced the \emph{Mimic FBC}, a learned FBC trained by trajectory alignment to imitate a target WBC under matched conditions, including its deviations from the root command.
Two design choices make the Mimic FBC accurate enough to support transfer back to the WBC.
The first is training across the WBC's full-body DR distribution, which our ablations show is essential.
Conditioning on the DR parameters gives a modest further improvement without coupling the skill controller to DR state.
The second is adding end-effector force perturbations to the target trajectories.
These bring object-interaction contact forces into the Mimic FBC's training distribution without requiring task-specific training data.
We instantiated the Mimic FBC for the Digit V3 humanoid, using the Masked Humanoid Controller (MHC) as the WBC.
Across four box-manipulation skills evaluated on the WBC, the Direct FBC sufficed on the stepping tasks and the Mimic FBC was required on the standing tasks.
The two FBCs cut simulation time per policy step by $1.7$--$2.0\times$ and $2.3$--$2.7\times$ on CPU, and by more than $4\times$ on GPU, relative to the WBC baseline.
The Mimic FBC pays for its own training within about one skill-controller run.
More broadly, replacing a WBC with an FBC is one instance of a general recipe: strategically simplify the robot model, then recover the missing dynamics by imitation where the simplification alone falls short.
It applies wherever a coarse interface separates a high-level policy from a costly lower-level system.

%%%%%%%%%%%%%%%%%%%%%%%%%%%%%%%%%%%%%%%%%%%%%%%%%%%%%%%%%%%%%%%%%%%%%%%%%%%%%%%%
\bibliographystyle{IEEEtranBST/IEEEtran}
\bibliography{mybib}

\end{document}